\pdfoutput=1
\documentclass[10pt,twocolumn]{article}

\usepackage[letterpaper,margin=0.72in,columnsep=0.24in]{geometry}
\usepackage[utf8]{inputenc}
\usepackage[T1]{fontenc}
\usepackage{microtype}
\usepackage{amsmath,amssymb}
\usepackage{booktabs}
\usepackage{graphicx}
\usepackage{xcolor}
\usepackage{listings}
\usepackage{caption}
\usepackage{enumitem}
\usepackage[numbers,sort&compress]{natbib}
\usepackage[colorlinks=true,linkcolor=blue!55!black,citecolor=blue!55!black,urlcolor=blue!55!black]{hyperref}

\setlist{nosep,leftmargin=1.3em}
\definecolor{codebg}{RGB}{248,249,251}
\definecolor{codeframe}{RGB}{210,216,224}
\definecolor{codekw}{RGB}{31,78,121}
\definecolor{codecm}{RGB}{100,115,128}

\lstdefinestyle{cudaswar}{
  language=C++,
  basicstyle=\ttfamily\scriptsize,
  backgroundcolor=\color{codebg},
  frame=single,
  rulecolor=\color{codeframe},
  keywordstyle=\color{codekw}\bfseries,
  commentstyle=\color{codecm}\itshape,
  breaklines=true,
  columns=fullflexible,
  keepspaces=true,
  xleftmargin=0.4em,
  xrightmargin=0.4em,
  aboveskip=0.5em,
  belowskip=0.5em
}

\newcommand{\bp}{\texttt{MXFP4-BP211}}

\title{\Large\bfseries MXFP4-BP211: Zero-Overhead Progressive Bit-Plane Decomposition for\\Per-Request Precision Scaling on Unified-Memory Blackwell MoEs}

\author{
  Eduardo Fonseca\thanks{Code and 30-second Blackwell microbenchmark suite: \url{https://github.com/ebfio/mxfp4-bp211}} \\
  Aboard AI, Inc. \\
  \texttt{eduardo@aboardai.com} \\
  \small ORCID: \href{https://orcid.org/0009-0001-7760-3278}{0009-0001-7760-3278}
}
\date{}

\begin{document}
\maketitle

\begin{abstract}
Serving trillion-parameter Mixture-of-Experts (MoE) models on unified-memory workstation clusters exposes a sharp bandwidth-versus-precision wall. On \texttt{moonshotai/Kimi-K3.1-Pro} ($2.78\text{T}$ total / $104\text{B}$ active parameters, $1.32\text{ TiB}$ native \texttt{MXFP4} experts), over half of all routed experts must reside in coherent host memory and stream across NVLink-C2C. Auditing $n{=}96$ real experts ($3.17\text{B}$ weights) establishes a block-32 lossless conditional entropy floor of $3.6400\text{ bpw}$, ruling out lossless 2--3\,bpw compression, while dual-copy storage overflows host RAM.

We present \bp{}, a progressive bit-plane layout and register-level unpack primitive that delivers per-request 2/3/4-bit precision with \textbf{0\,B extra RAM}, \textbf{0\,B extra disk}, \textbf{0 extra CUDA graphs}, and \textbf{0.52\,MiB HBM} for per-mode scales. \bp{} transposes native OCP \texttt{E2M1} nibbles into three 64\,KiB-page- and 128\,B-cache-line-disjoint planes (\texttt{[hi2\,|\,mid1\,|\,fine1]}), unpacked via 5 logical SWAR operations directly into Blackwell FP4 Tensor Cores (\texttt{SM103} \texttt{tcgen05}, \texttt{SM120} \texttt{mxf4}) with warp-level mixed-batch $\max$ safety and cooperative 0-ULP 4-bit HBM promotion. Across $n{=}16$ real experts ($48$ matrices), \texttt{balanced} ($3.04\text{ bpw}$) lowers relative L2 error by \textbf{7.3\%} vs.\ standalone 3-bit \texttt{p3-trick-vm} ($0.215648$ vs.\ $0.232577$) while preserving 0-ULP 4-bit recovery. On live silicon (0 spills across $16/16$ kernels), \texttt{fast} ($2.04\text{ bpw}$) reaches \textbf{$1.94\times$} ($98.0\%$ cap) on GB300 NVLink-C2C, \textbf{$1.979\times$} ($99.9\%$ cap) on RTX PRO 6000 PCIe Gen5, and \textbf{$1.40\times$--$1.61\times$ faster than flat \texttt{MXFP4}} straight out of $1{,}647\text{ GB/s}$ GDDR7 via native \texttt{mxf4} Tensor Cores. Deployed end-to-end on dual GB300 serving $2.78\text{T}$ \texttt{Kimi-K3.1-Pro} ($1\text{M}$ KV, $973/973$ reqs, 0 errors), \bp{} accelerates cold $64\text{K}$ prefill by $+64.9\%$ (\texttt{balanced}) and $+81.0\%$ (\texttt{fast}) relative to \texttt{BP211 high} ($2{,}747 \pm 717\text{ tok/s}$), edging past the \texttt{v3.0a} flat-\texttt{MXFP4} peak ($4{,}917 \to 5{,}017\text{ tok/s}$), cuts cold TTFT $2.07\times$, and sweeps a clean monotonic decode-KLD frontier ($T{=}1$: $0.0081 \to 0.0106 \to 0.0243$); on single-stream $C{=}1$ cold-prose decode, un-fused cold-stream launch overhead plus speculative acceptance sensitivity makes \texttt{fast} a wash to slightly slower than \texttt{high} ($59.81$ vs.\ $66.89\text{ tok/s}$, analyzed in \S\ref{sec:e2e}).
\end{abstract}

\section{Introduction}
\label{sec:intro}

\subsection{The Unified-Memory 1T-Class MoE Bandwidth-vs.-Precision Wall}
Sparse Mixture-of-Experts (MoE) models have crossed the two-trillion-parameter scale while holding active parameters per token near $100\text{B}$. Our primary workload, \texttt{moonshotai/Kimi-K3.1-Pro}~\cite{moonshot2025kimi}, comprises $2.780\text{T}$ total parameters ($104\text{B}$ active, $1{,}454.00\text{ GiB}$ upstream safetensors) across $93$ layers, including $92$ Latent SiTU MoE layers ($896$ routed experts per layer, top-16 routing, hidden latent dimension $3{,}584$, intermediate dimension $3{,}072$, $\mathrm{SiTU}(\beta{=}4.0, \text{lin\_}\beta{=}25.0)$). Its $92 \times 896 = 82{,}432$ routed experts are quantization-aware-trained (QAT) in OCP \texttt{MXFP4}~\cite{ocp2023mxfp4,rouhani2023microscaling} (\texttt{E2M1} nibbles with block-32 \texttt{UE8M0} scales), consuming $1{,}347.12\text{ GiB}$ ($1.32\text{ TiB}$) raw ($4.2500\text{ bpw}$: $33{,}030{,}144$ weights and $1{,}032{,}192$ scales per expert), or $1{,}279.8\text{ GiB}$ ($639.92\text{ GiB/rank}$ under EP=2) after lossless 1-bit Compressed Scale Factor encoding (\texttt{csf\_tma\_v2}, $4.0377\text{ bpw}$).

Dual-station unified-memory Grace-Blackwell clusters—pairing two NVIDIA DGX Station GB300 nodes ($2 \times [250\text{ GiB}$ HBM3e \texttt{SM103} $+ 494.5\text{ GiB}$ Grace LPDDR5X]) with two RTX PRO 6000 Blackwell sidecars ($2 \times 95.6\text{ GiB}$ [$97{,}887\text{ MiB}$] total physical GDDR7 reported by NVML/driver; $95.03\text{ GiB}$ CUDA-allocatable usable VRAM, \texttt{SM120})—offer $\sim 690\text{ GiB}$ aggregate GPU VRAM and $\sim 989\text{ GiB}$ coherent host RAM. Even filling every GPU slot ($12{,}050$ HBM3e slots $+ 7{,}628$ RTX slots per rank), over half of all routed experts ($21{,}538$/rank) must reside in Grace LPDDR5X and stream across NVLink-C2C ($\sim 250$--$450\text{ GB/s}$ vs.\ $\sim 6.8$--$8.0\text{ TB/s}$ HBM3e). This hierarchy creates a stark dilemma:
\begin{itemize}
  \item \textbf{Static 4-bit \texttt{MXFP4} over NVLink-C2C} preserves exact upstream QAT fidelity—measured live at $0.00585 \pm 0.01017$ incremental $T{=}1$ KLD ($98.28\%$ top-1 agreement) on our \texttt{v3.0a} flat-\texttt{MXFP4} baseline—at the cost of $16.67\text{ MB}$ per cold expert.
  \item \textbf{Static 2-bit cold weights} halve C2C bytes ($\sim 2\times$) but inflate KLD $\sim 6\times$ ($0.034$--$0.038$) and permanently discard the native 4-bit weights.
  \item \textbf{Lossless entropy wall:} Auditing $n{=}96$ real \texttt{Kimi-K3.1-Pro} experts ($3.17\text{B}$ weights across L1/L3/L47/L87) measures $H_0(\text{16-sym}) = 3.759$--$3.769\text{ bpw}$ with uncorrelated signs ($H(\text{sign}) = 1.000000\text{ b}$, adjacent match $49.9991\%$). Even after canonicalizing redundant signed zeros ($+0.0$ and $-0.0$ each at $6.042\%$, reclaiming $0.12084\text{ bpw} = 19.15\text{ GiB/rank}$), the \textbf{absolute block-32 conditional Shannon floor is $3.6400\text{ bpw}$} ($576.88\text{ GiB/rank}$), proving lossless compression cannot reach 2--3~bpw.
  \item \textbf{Dual-copy storage overflows host RAM:} A single 4-bit Grace tier already uses $\sim 346\text{ GiB}$ of $494.5\text{ GiB}$ host RAM alongside OS buffers and $1\text{M}$-token KV caches.
\end{itemize}

\subsection{Why Existing Progressive Quantization Falls Short on Blackwell}
Prior progressive/nested schemes—Any-Precision LLM~\cite{park2024anyprecision}, BitStack~\cite{wang2024bitstack}, and Matryoshka Quantization~\cite{nair2025matquant}—target integer weights (\texttt{INT2/3/4}) and rely on shared-memory LUTs or software FP16/BF16 dequantization. On Blackwell~\cite{nvidia2025blackwell}, abandoning native FP4 Tensor Core MMA (\texttt{SM103} \texttt{tcgen05} at 15\,PFLOPS; \texttt{SM120} \texttt{mxf4} \texttt{m16n8k64}) for FP16/BF16 MMA (2.5\,PFLOPS) forfeits $6\times$ peak compute and cannot losslessly reconstruct native floating-point \texttt{MXFP4}. As our live \texttt{SM120} ablation confirms (\S\ref{sec:sm120}), SIMT scalar FMA stalls at $\sim 490\text{ GB/s}$ ($1.00$--$1.02\times$ at $M{=}4/8$).

\subsection{Contributions}
This paper makes a single, focused systems contribution—\bp{}—evaluated end-to-end across both datacenter (\texttt{SM103} GB300) and workstation (\texttt{SM120} RTX PRO 6000) Blackwell silicon:
\begin{enumerate}
  \item \textbf{64\,KiB- \& 128\,B-Disjoint \bp{} Representation (\S\ref{sec:repr}):} Exact transposition of native \texttt{E2M1} ($[s, e_1, e_0, m_0]$) + 1-bit \texttt{UE8M0} CSF weights into three contiguous, OS-page- and cache-line-disjoint planes (\texttt{[hi2 | mid1 | fine1]}) at \textbf{0\,B extra RAM}, \textbf{0\,B extra disk}, and \textbf{0.52\,MiB HBM} for \texttt{alpha\_modes}.
  \item \textbf{5-Logical-Op Branchless SWAR Unpack Into Blackwell FP4 Tensor Cores (\S\ref{sec:swar}):} Register-only, LUT-free, SMEM-free reconstruction of \texttt{fast} ($2.0377\text{ bpw}$), \texttt{balanced} ($3.0377\text{ bpw}$), and \texttt{high} ($4.0377\text{ bpw}$, 0-ULP) feeding \texttt{tcgen05} and \texttt{mxf4} Tensor Cores directly.
  \item \textbf{Zero-Graph-Overhead Runtime Integration \& Lossless HBM Cache Coherency (\S\ref{sec:runtime}):} Single-CUDA-graph per-request mode switching (0 extra graphs, 0 recapture, 0 allocs), warp-level mixed-batch $\max$ safety, cooperative 0-ULP 4-bit HBM promotion (\texttt{kLayerFlagBp211Host}), and a $21.03\times$-faster 32-thread GIL-released CPU packer.
  \item \textbf{Cross-Architecture Silicon \& Live 2.78T Serving Proof (\S\ref{sec:acc}--\S\ref{sec:e2e}):} Real-weight proof ($n{=}16$ experts / $48$ matrices) that \texttt{BP211 balanced} lowers relative L2 error by $7.3\%$ vs.\ standalone \texttt{p3-trick-vm}; 0-warning / 0-spill PTX across $7/7$ \texttt{sm\_103a} and $9/9$ \texttt{sm\_120a} kernels; live GB300 NVLink-C2C speedups of $1.94\times$ ($98.0\%$ cap) prefill / $1.83\times$ decode; live RTX PRO 6000 PCIe Gen5 speedups of $1.979\times$ ($99.9\%$ cap) and pure-GDDR7 ($1{,}647\text{ GB/s}$) native \texttt{mxf4} TC speedups of $1.40\times$--$1.61\times$ over \texttt{flat} at $M{=}1$ ($1.28\times$--$1.53\times$ at $M{=}8$); and full dual-station $2.78\text{T}$ isolated serving (\texttt{defer\_mode = 0.0}, $973/973$ requests, 0 errors) delivering $+81.0\%$ cold $64\text{K}$ prefill vs.\ \texttt{BP211 high} ($5{,}017\text{ tok/s}$ peak, edging past \texttt{v3.0a} flat's $4{,}917\text{ tok/s}$), $2.07\times$ faster cold TTFT, $10/10$ reasoning/coding pass rate across all modes, and a monotonic live decode-KLD Pareto curve (Method~B $T{=}1$: $0.00805 \to 0.01058 \to 0.02429$).
\end{enumerate}

Orthogonal runtime architectures—including coordination-free SMR caching, AttnRes block deferral, and \texttt{LOCK}$\leftrightarrow$\texttt{HOME} failover pioneered by Gradient Dissent (\texttt{chronarion})~\cite{chronarion2026derpk31duo}—are explicitly scoped as external system context (\S\ref{sec:related}), and our end-to-end serving evaluation (\S\ref{sec:e2e}) isolates \bp{} cleanly at \texttt{defer\_mode = 0.0}.

\begin{figure*}[t]
  \centering
  \includegraphics[width=\textwidth]{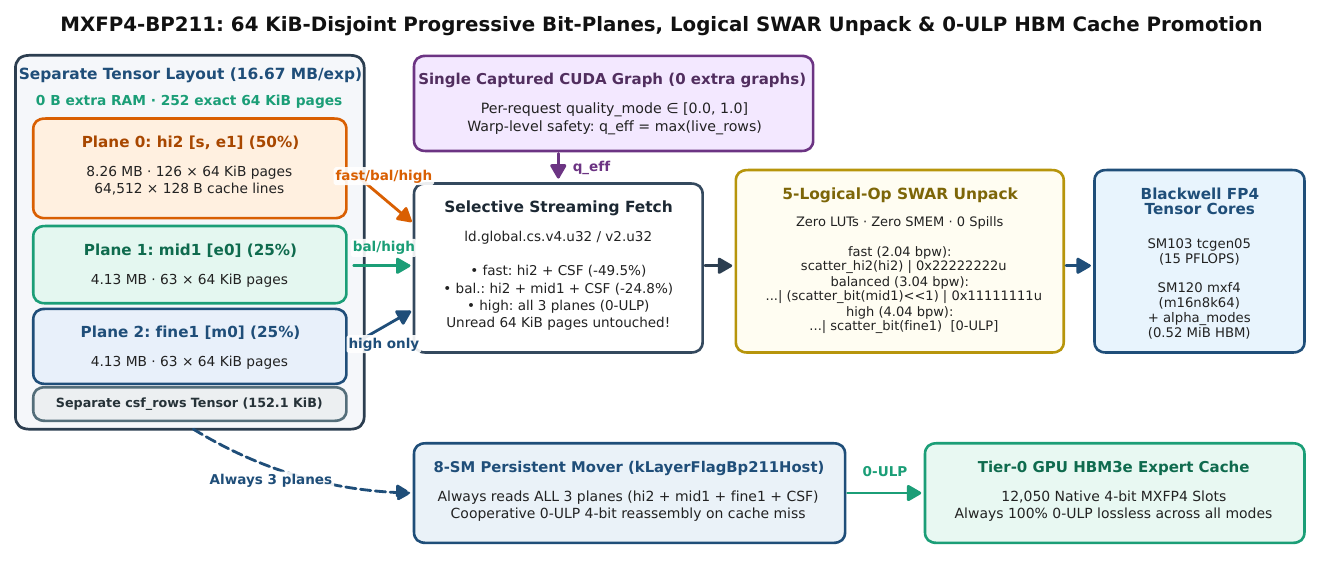}
  \caption{End-to-end \bp{} architecture: 64\,KiB-page- and 128\,B-cache-line-disjoint \texttt{[hi2 | mid1 | fine1]} storage across separate contiguous weight and scale tensors (0\,B extra RAM/disk), warp-level mixed-batch $\max$ resolution inside a single captured CUDA graph, selective streaming loads (\texttt{ld.global.cs.v4.u32}/\texttt{v2.u32}), 5-logical-op branchless SWAR unpack straight into Blackwell FP4 Tensor Cores, and cooperative 0-ULP 4-bit HBM cache promotion (\texttt{kLayerFlagBp211Host}).}
  \label{fig:arch}
\end{figure*}

\section{Progressive Bit-Plane Representation}
\label{sec:repr}

\subsection{Native \texorpdfstring{\texttt{E2M1}}{E2M1} Stratification and 64~KiB / 128~B Disjoint Planes}
OCP \texttt{MXFP4}~\cite{ocp2023mxfp4} encodes each weight as a 4-bit \texttt{E2M1} nibble $n = [s, e_1, e_0, m_0]$ sharing one 8-bit \texttt{UE8M0} exponent per 32 elements:
\begin{equation}
  \resizebox{\dimexpr\columnwidth-2.5em\relax}{!}{$\displaystyle
  v(s, e_1, e_0, m_0) = (-1)^s \cdot
  \begin{cases}
    0.5\,m_0 & (e_1, e_0) = (0,0), \\
    2^{2e_1 + e_0 - 1}(1 + 0.5\,m_0) & \text{else},
  \end{cases}$}
\end{equation}
enumerating unsigned magnitudes $\{0.0, 0.5, 1.0, 1.5, 2.0, 3.0, 4.0, 6.0\}$. Across our $n{=}64$ nibble-stratification cohort of real \texttt{Kimi-K3.1-Pro} experts (L1/L3, matching L47/L87 within $0.1\text{ pp}$; distinct from the $n{=}96$ L1/L3/L47/L87 entropy-audit cohort in \S\ref{sec:intro} and the $n{=}16$ / $48$-matrix accuracy cohort in \S\ref{sec:acc}), weights stratify cleanly along \texttt{E2M1}'s bit hierarchy: $68.12\%$ carry $e_1{=}0$ ($0.0$: $12.084\%$, $0.5$: $22.062\%$, $1.0$: $18.966\%$, $1.5$: $15.007\%$) and $31.88\%$ carry $e_1{=}1$ ($2.0$: $14.916\%$, $3.0$: $10.346\%$, $4.0$: $5.373\%$, $6.0$: $1.246\%$).

One \texttt{Kimi-K3.1-Pro} routed expert comprises fused gate/up \texttt{w13\_packed} ($[6144, 3584]$, $11{,}010{,}048\text{ B} = 168 \times 64\text{ KiB}$ pages/exp) and down projection \texttt{w2\_packed} ($[3584, 3072]$, $5{,}505{,}024\text{ B} = 84 \times 64\text{ KiB}$ pages/exp), totaling $33{,}030{,}144$ weights ($16{,}515{,}072\text{ B} = 252 \times 64\text{ KiB}$ pages), plus \texttt{csf\_rows} ($155{,}776\text{ B/exp} = 0.0377\text{ bpw}$; $16{,}670{,}848\text{ B/exp} = 4.0377\text{ bpw}$ total). Specifically, the $155{,}776\text{ B}$ lossless 1-bit \texttt{csf\_tma\_v2} scale payload consists of $129{,}024\text{ B}$ ($1{,}032{,}192 \times 1\text{ bit}$) of 1-bit scale flags plus $26{,}752\text{ B}$ ($0.0065\text{ bpw}$) of per-row \texttt{UE8M0} base anchors, exception tables, and $256\text{ B}$ TMA alignment padding. Crucially, \texttt{w13\_packed}, \texttt{w2\_packed}, and \texttt{csf\_rows} are stored in \textbf{separate contiguous tensors} rather than interleaved per expert; because $168$ and $84$ are exact integer multiples of $64\text{ KiB}$, every expert's weight planes begin on exact $64\text{ KiB}$ OS-page and $128\text{ B}$ cache-line boundaries ($126 + 63 + 63 = 252$ exact pages across \texttt{w13} + \texttt{w2}, Fig.~\ref{fig:arch}):
\begin{itemize}
  \item \textbf{Plane 0 (\texttt{hi2}, 50\%, $[s, e_1]$):} $8{,}257{,}536\text{ B/exp} = 126 \times 64\text{ KiB}$ OS pages ($64{,}512 \times 128\text{ B}$ cache lines).
  \item \textbf{Plane 1 (\texttt{mid1}, 25\%, $[e_0]$):} $4{,}128{,}768\text{ B/exp} = 63 \times 64\text{ KiB}$ pages ($32{,}256 \times 128\text{ B}$ lines).
  \item \textbf{Plane 2 (\texttt{fine1}, 25\%, $[m_0]$):} $4{,}128{,}768\text{ B/exp} = 63 \times 64\text{ KiB}$ pages ($32{,}256 \times 128\text{ B}$ lines).
  \item \textbf{Separate \texttt{csf\_rows} scale tensor:} $155{,}776\text{ B/exp}$ ($129{,}024\text{ B}$ 1-bit flags $+ 26{,}752\text{ B}$ anchors/exceptions/TMA padding; $0.0377\text{ bpw}$).
\end{itemize}
Because Grace Linux uses 64\,KiB OS pages and Blackwell L2/C2C/GDDR7 transfers use 128\,B cache lines, strict per-tensor plane alignment guarantees that streaming loads (\texttt{ld.global.cs.v4.u32}/\texttt{v2.u32}) in \texttt{fast} mode touch \emph{zero} pages or cache lines of \texttt{mid1} or \texttt{fine1}, and \texttt{balanced} touches \emph{zero} pages of \texttt{fine1}. Total storage overhead is \textbf{0\,B extra RAM}, \textbf{0\,B extra disk}, and \textbf{0.52\,MiB HBM} across all 92 MoE layers for per-matrix Frobenius variance-matching scales \texttt{alpha\_modes}.

\subsection{Five-Logical-Op Branchless SWAR Unpack Into FP4 Tensor Cores}
\label{sec:swar}
To sustain full Blackwell FP4 Tensor Core throughput without LUTs or shared memory, \bp{} reconstructs eight 4-bit \texttt{E2M1} nibbles inside a single \texttt{uint32\_t} register via a compact branchless SWAR composition—requiring at most 5 logical SWAR operations in \texttt{balanced} mode (two bit-plane scatters, a 1-bit shift, and two bitwise ORs; 2 in \texttt{fast}, 6 in \texttt{high}, Listing~\ref{lst:swar}) that lowers into a short branchless integer shift/mask/OR PTX sequence with zero LUTs, zero shared memory, and zero register spills across all 16 compiled \texttt{sm\_103a}/\texttt{sm\_120a} kernels. Let \texttt{scatter\_hi2(hi2)} deposit 16 packed $[s, e_1]$ bit-pairs into bits $[3{:}2]$ of eight nibbles, and let \texttt{scatter\_bit(p)} deposit 8 packed bits into bit $[0]$ of those eight nibbles.

\begin{lstlisting}[style=cudaswar,caption={Branchless logical SWAR unpack (5 logical ops in \texttt{balanced}) reconstructing native \texttt{E2M1} register operands straight into Blackwell FP4 Tensor Cores (0 LUTs, 0 SMEM).},label={lst:swar}]
// fast (2.04 bpw, q<0.25): {+-1,+-4} * alpha_vm (~0.728)
uint32_t w_fast = scatter_hi2(hi2) | 0x22222222u;

// balanced (3.04 bpw): {+-0.5..+-6} * alpha (~0.803)
uint32_t w_bal  = scatter_hi2(hi2) | (scatter_bit(mid1) << 1)
                | 0x11111111u;

// high (4.04 bpw, q>=0.75): 0-ULP bit-exact native MXFP4
uint32_t w_high = scatter_hi2(hi2) | (scatter_bit(mid1) << 1)
                | scatter_bit(fine1);
\end{lstlisting}

In \texttt{fast} mode, ORing \texttt{0x22222222u} sets $(e_0, m_0){=}(1,0)$, mapping $e_1{=}0 \to \pm 1.0$ and $e_1{=}1 \to \pm 4.0$, followed by epilogue scaling $\alpha_{\text{vm}} = \|W_{\text{MXFP4}}\|_F / \|W_{\text{fast}}\|_F \approx 0.728$ ($8{,}413{,}312\text{ B/exp}$, $-49.5\%$ bytes, $1.981\times$ wire cap). In \texttt{balanced} mode, restoring $e_0$ and ORing \texttt{0x11111111u} sets $m_0{=}1$, mapping the four $(e_1,e_0)$ strata to $\{\pm 0.5, \pm 1.5, \pm 3.0, \pm 6.0\}$ ($12{,}542{,}080\text{ B/exp}$, $-24.8\%$ bytes, $1.329\times$ cap). Because the midpoint-to-endpoint ratio is constant across every normal octave ($1.25/1.5 = 2.5/3.0 = 5.0/6.0 = 0.833$), a single per-matrix $\alpha_{\text{vm}} \approx 0.803$ centers all active magnitude buckets simultaneously without LUTs. In \texttt{high} mode, all four bits $[s, e_1, e_0, m_0]$ reconstruct \textbf{0-ULP bit-exact native \texttt{MXFP4}} ($\alpha{=}1.0$).

\section{Zero-Graph-Overhead Runtime Integration}
\label{sec:runtime}

\subsection{Single-CUDA-Graph Switching and Mixed-Batch \texorpdfstring{$\max$}{max} Safety}
Capturing separate CUDA graphs per precision tier would triple graph capture latency and workspace pools across $>100$ serving shapes. \bp{} executes all three tiers inside \textbf{one captured graph per shape (0 extra graphs, 0 recapture, 0 allocs)}: each request writes \texttt{quality\_mode} $\in [0.0, 1.0]$ into runtime parameter buffers, and a warp-level resolution kernel reduces
\begin{equation}
  q_{\text{eff}} = \max_{r \in \text{live\_rows}} \texttt{quality\_mode}[r]
\end{equation}
before cold-expert unpack. Thus a co-batched \texttt{fast} request \emph{never} downgrades a concurrent \texttt{high} or \texttt{balanced} request—preserving per-request quality SLAs without partitioning continuous batches.

\subsection{Cooperative 0-ULP HBM Cache Promotion and Parallel Packing}
In unified-memory MoE runtimes~\cite{nvidia2026hyperflare}, an 8-SM Green-Context persistent mover asynchronously promotes hot Grace experts into Tier-0 GPU HBM cache slots ($12{,}050$ native 4-bit slots on GB300). Flagging BP211 layers with \texttt{kLayerFlagBp211Host} directs the persistent mover to unconditionally read all three planes (\texttt{hi2 + mid1 + fine1 + CSF}) and reassemble \textbf{100\% 0-ULP native 4-bit \texttt{MXFP4}} into HBM regardless of the requesting client's \texttt{quality\_mode} (Fig.~\ref{fig:arch}), preventing lossy pollution of the hot tier.

To eliminate offline export bottlenecks across $1.32\text{ TiB}$ of experts, a 32-thread GIL-released CPU bit-plane packer transposes all three planes and computes \texttt{alpha\_modes} in one pass, delivering a verified \textbf{$21.03\times$ speedup} with 0-ULP round-trip parity.

\section{Real-Weight Quantization Accuracy}
\label{sec:acc}

\begin{figure*}[t]
  \centering
  \includegraphics[width=\textwidth]{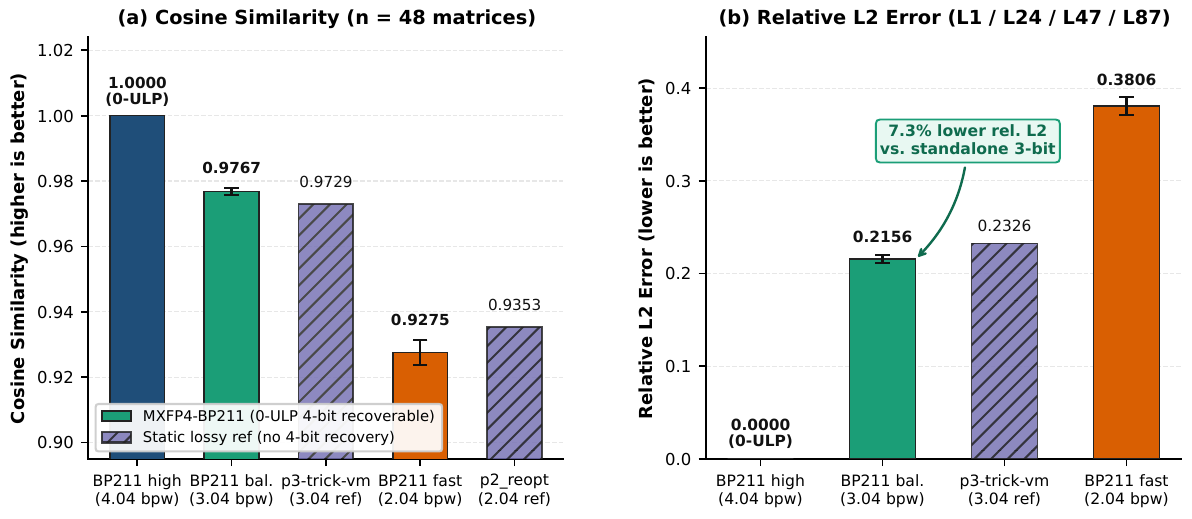}
  \caption{Real-weight reconstruction fidelity on $n{=}16$ \texttt{Kimi-K3.1-Pro} routed experts ($48$ matrices across L1, L24, L47, L87; error bars show $\pm 1\,\text{std}$, $\text{ddof}{=}1$). Solid bars preserve 0-ULP 4-bit recovery at 0\,B extra RAM; hatched bars denote static lossy baselines. \texttt{BP211 balanced} lowers relative L2 error by $7.3\%$ vs.\ standalone \texttt{p3-trick-vm}.}
  \label{fig:acc}
\end{figure*}

We evaluated \bp{} on $n{=}16$ real \texttt{Kimi-K3.1-Pro} routed experts ($48$ weight matrices across L1, L24, L47, L87) against native \texttt{MXFP4} (Table~\ref{tab:acc}, Fig.~\ref{fig:acc}).

\begin{table*}[t]
  \centering
  \caption{Real-weight reconstruction accuracy across $n{=}16$ \texttt{Kimi-K3.1-Pro} routed experts ($48$ matrices across L1, L24, L47, L87; mean $\pm$ std, $\text{ddof}{=}1$).}
  \label{tab:acc}
  \scriptsize
  \resizebox{\textwidth}{!}{%
  \begin{tabular}{@{}lrrrrrrrrcc@{}}
    \toprule
    \textbf{Representation / Mode} & \textbf{Bytes / Exp} & \textbf{bpw} & \textbf{Wire Cap} & $\Delta$\textbf{Bytes} & $\alpha_{\text{vm}}$ & \textbf{Cosine Sim.} & \textbf{Rel.\ L2 Err.} & \textbf{0-ULP 4b?} & \textbf{FP4 TC?} \\
    \midrule
    \textbf{\texttt{BP211 high}} ($q \ge 0.75$) & 16,670,848 & \textbf{4.0377} & $1.00\times$ & $0.0\%$ & 1.000 & \textbf{1.000000 $\pm$ 0.000000} & \textbf{0.000000} & \textbf{Yes} & \textbf{Yes} \\
    \textbf{\texttt{BP211 balanced}} ($[0.25,0.75)$) & 12,542,080 & \textbf{3.0377} & \textbf{1.33$\times$} & $-24.8\%$ & $\sim$0.803 & \textbf{0.976738 $\pm$ 0.001022} & \textbf{0.215648 $\pm$ 0.004551} & \textbf{Yes} & \textbf{Yes} \\
    \textit{Standalone \texttt{p3-trick-vm} (ref)} & 12,540,576$^\dagger$ & 3.0374$^\dagger$ & $1.33\times$ & $-24.8\%$ & 1.1616$^\dagger$ & 0.972947 & 0.232577 & No & Yes \\
    \textbf{\texttt{BP211 fast}} ($q < 0.25$) & 8,413,312 & \textbf{2.0377} & \textbf{1.98$\times$} & $-49.5\%$ & $\sim$0.728 & \textbf{0.927544 $\pm$ 0.003776} & \textbf{0.380555 $\pm$ 0.009511} & \textbf{Yes} & \textbf{Yes} \\
    \textit{Standalone \texttt{p2\_05\_20\_reopt} (ref)} & $\sim$8.41\,MB & $\sim$2.04 & $\sim$1.98$\times$ & $-49.5\%$ & re-opt & 0.935309 & --- & No & --- \\
    \textit{Ablation: \texttt{fast} + per-row FP16} & $\sim$8.41\,MB & $\sim$2.04 & $\sim$1.98$\times$ & $-49.5\%$ & per-row & $\sim$0.9288 ($+0.0013$) & --- & Yes & \textbf{No} \\
    \bottomrule
  \end{tabular}%
  }
  \vspace{2pt}
  {\footnotesize $^\dagger$Verified on $n{=}8$ real L1 experts ($24$ matrices, $12{,}540{,}576 \pm 284\text{ B/exp}$); in a full 93-layer FP64 KLD sweep ($n{=}16$ windows / $32{,}768$ tok), \texttt{p3-trick-vm} cut 100\%-MoE KLD $-53.96\%$ vs.\ 2-bit \texttt{p2-trick} ($0.09277 \pm 0.13153$ vs.\ $0.20152 \pm 0.21383$, PPL $2.924$ vs.\ official $2.923$).}
\end{table*}

Three findings emerge: (1) \textbf{\texttt{BP211 balanced} strictly dominates standalone 3-bit \texttt{p3-trick-vm}}, lowering relative L2 error by \textbf{7.3\%} ($0.215648$ vs.\ $0.232577$) at identical $3.04\text{ bpw}$ while keeping lossless 4-bit upgradeability; (2) \textbf{\texttt{BP211 fast} incurs an honest $-0.0078$ cosine tradeoff} vs.\ unconstrained re-optimized 2-bit (\texttt{p2\_05\_20\_reopt}, $0.935309$), which permanently destroys 3-bit and 4-bit recovery; and (3) \textbf{per-row FP16 centroids add only $+0.0013$ cosine} while breaking native \texttt{E2M1} Tensor Core compatibility ($6\times$ lower peak MMA).

\section{Real-Silicon Blackwell Microbenchmarks (\texorpdfstring{\texttt{SM103} \& \texttt{SM120}}{SM103 and SM120})}
\label{sec:silicon}

\subsection{Offline \texorpdfstring{\texttt{SM103a}}{SM103a} and \texorpdfstring{\texttt{SM120a}}{SM120a} PTX Compilation Receipts}
All \textbf{$7/7$ \texttt{sm\_103a}} kernels (\texttt{-arch=sm\_103a --ptx}) and all \textbf{$9/9$ \texttt{sm\_120a}} kernels (\texttt{-gencode arch=compute\_120a,code=sm\_120a}) compile under \texttt{nvcc 13.3} with \textbf{0 warnings, 0\,B stack frame, and 0 register spills across all 16 kernels}. Disassembled PTX confirms non-allocating streaming loads (\texttt{ld.global.cs.v4.u32} and \texttt{ld.global.cs.v2.u32})~\cite{nvidia2025ptx}.

\subsection{Live GB300 (\texorpdfstring{\texttt{SM103}}{SM103}) NVLink-C2C Gate \texorpdfstring{\texttt{V31-A}}{V31-A} Receipts}
On live datacenter \textbf{NVIDIA GB300 (\texttt{cc 10.3}, 152~SMs)} silicon ($n{=}20$ timed CUDA events per cell, Table~\ref{tab:gb300}), every runtime gate passes: single-graph $0.0 \to 0.5 \to 1.0$ flip (0 recapture, 0 allocs), \texttt{high} 0-ULP bitwise parity, mixed-batch $\max$ safety, and $3/3$ real 8-SM persistent mover \texttt{kLayerFlagBp211Host} 0-ULP HBM promotions.

\begin{table*}[t]
  \centering
  \caption{Live NVIDIA GB300 (\texttt{SM103}, \texttt{cc 10.3}, 152~SMs) Gate \texttt{V31-A} Grace LPDDR5X $\to$ HBM3e NVLink-C2C microbenchmarks ($n{=}20$, median $\pm$ std).}
  \label{tab:gb300}
  \scriptsize
  \resizebox{\textwidth}{!}{%
  \begin{tabular}{@{}llrrrrrr@{}}
    \toprule
    \textbf{Workload (NVLink-C2C)} & \textbf{Mode (bpw)} & \textbf{Wire Cap} & \textbf{Latency (med $\pm$ std)} & \textbf{Per-Expert} & \textbf{Eff.\ C2C BW} & \textbf{Speedup} & \textbf{Cap Eff.} \\
    \midrule
    Prefill (64-exp slice) & \texttt{high} (4.0377) & $1.00\times$ & $4.122 \pm 0.010\text{ ms}$ & $64.4\,\mu\text{s}$ & $258.85\text{ GB/s}$ & $1.00\times$ & $100.0\%$ \\
    Prefill (64-exp slice) & \texttt{balanced} (3.0377) & $1.33\times$ & $3.541 \pm 0.010\text{ ms}$ & $55.3\,\mu\text{s}$ & --- & \textbf{1.16$\times$} & $87.2\%$ \\
    Prefill (64-exp slice) & \textbf{\texttt{fast} (2.0377)} & $1.98\times$ & \textbf{$2.122 \pm 0.008\text{ ms}$} & \textbf{$33.2\,\mu\text{s}$} & \textbf{$253.78\text{ GB/s}$} & \textbf{1.94$\times$} & \textbf{98.0\%} \\
    \midrule
    Decode (4-exp compaction) & \texttt{high} (4.0377) & $1.00\times$ & $250.7 \pm 2.2\,\mu\text{s}$ & $62.7\,\mu\text{s}$ & $266.04\text{ GB/s}$ & $1.00\times$ & $100.0\%$ \\
    Decode (4-exp compaction) & \texttt{balanced} (3.0377) & $1.33\times$ & $212.9 \pm 2.9\,\mu\text{s}$ & $53.2\,\mu\text{s}$ & --- & \textbf{1.18$\times$} & $88.7\%$ \\
    Decode (4-exp compaction) & \textbf{\texttt{fast} (2.0377)} & $1.98\times$ & \textbf{$136.7 \pm 2.5\,\mu\text{s}$} & \textbf{$34.2\,\mu\text{s}$} & \textbf{$246.18\text{ GB/s}$} & \textbf{1.83$\times$} & \textbf{92.4\%} \\
    \bottomrule
  \end{tabular}%
  }
\end{table*}

On 64-expert C2C slices, \texttt{fast} achieves \textbf{$1.94\times$ speedup ($98.0\%$ of the $1.98\times$ theoretical wire cap)} while sustaining $253.78\text{ GB/s}$ (within $2.0\%$ of \texttt{high}'s $258.85\text{ GB/s}$)—confirming that 64\,KiB/128\,B disjointness eliminates unread-plane traffic and branchless SWAR compute hides completely behind NVLink-C2C. On 4-expert decode bursts, \texttt{fast} achieves \textbf{$1.83\times$} ($246.18\text{ GB/s}$). In \texttt{balanced} mode, issuing two address streams (\texttt{hi2} + \texttt{mid1}) while still writing full 4-bit staging tiles to HBM captures $87$--$89\%$ of theoretical scaling ($1.16\times$--$1.18\times$).

\subsection{Workstation Blackwell \texorpdfstring{\texttt{SM120}}{SM120} (RTX PRO 6000: PCIe Gen5 \& Pure-GDDR7 Roofline)}
\label{sec:sm120}
To prove cross-architecture generalization beyond datacenter \texttt{SM103}, we ran all $9/9$ \texttt{sm\_120a} kernels on a live \textbf{NVIDIA RTX PRO 6000 Blackwell Workstation Edition (\texttt{cc 12.0}, 188~SMs, $95.03\text{ GiB}$ CUDA-allocatable usable VRAM out of $95.6\text{ GiB}$ [$97{,}887\text{ MiB}$] total physical GDDR7 reported by NVML/driver)}. All functional and Tensor Core / GEMV parity gates pass on synthetic Gaussian \texttt{MXFP4} parity matrices (distinct from Table~\ref{tab:acc}'s real \texttt{Kimi-K3.1-Pro} weights): exhaustive $16{\times}8$ 0-ULP decode, single-graph $0 \to 0.5 \to 1$ mode flipping, mixed-batch $\max$ safety, and native \texttt{mxf4} Tensor Core parity across \texttt{high} (bit-exact 0-ULP vs.\ flat \texttt{MXFP4}, $\cos{=}1.000000$, rel.\ L2 $= 0.000000$), \texttt{balanced} ($\cos{=}0.977189$, rel.\ L2 $= 0.213688$), and \texttt{fast} ($\cos{=}0.911487$, rel.\ L2 $= 0.421252$).

\begin{figure*}[t]
  \centering
  \includegraphics[width=0.95\textwidth]{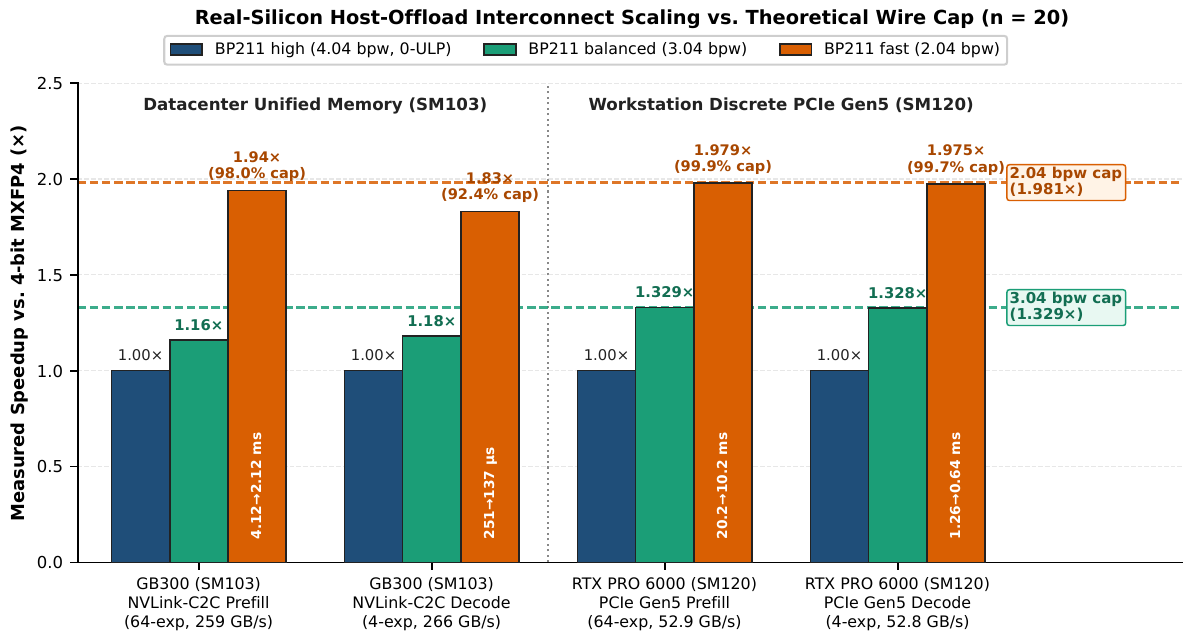}
  \caption{Real-silicon host-offload interconnect speedups vs.\ theoretical byte limits ($1.329\times$ for 3.04~bpw, $1.981\times$ for 2.04~bpw; $n{=}20$) across datacenter GB300 NVLink-C2C (\texttt{SM103}) and workstation RTX PRO 6000 PCIe Gen5 (\texttt{SM120}).}
  \label{fig:interconnect}
\end{figure*}

\paragraph{Host-RAM $\to$ \texttt{SM120} over PCIe Gen5 ($99.9\%$ Wire Efficiency).}
Over discrete PCIe Gen5 ($52.9\text{ GB/s}$ sustained, $n{=}20$, $0.99\text{ GiB}$ [$1.07\text{ GB}$] cold working set), \bp{} achieves virtually $100\%$ of theoretical byte scaling across \emph{both} \texttt{balanced} and \texttt{fast} modes (Table~\ref{tab:pcie}, Fig.~\ref{fig:interconnect}): $1.329\times$ ($100.0\%$ cap) and \textbf{$1.979\times$ vs.\ $1.981\times$ ($99.9\%$ wire cap)} on 64-expert prefill and $1.328\times$ / \textbf{$1.975\times$} on 4-expert cold decode.

\begin{table*}[t]
  \centering
  \caption{Live NVIDIA RTX PRO 6000 Blackwell (\texttt{SM120}, \texttt{cc 12.0}, 188~SMs) Host-RAM $\to$ GPU PCIe Gen5 cold unpack microbenchmarks ($n{=}20$, median $\pm$ std, $0.99\text{ GiB}$ [$1.07\text{ GB}$] cold working set).}
  \label{tab:pcie}
  \scriptsize
  \begin{tabular}{@{}llrrrrrr@{}}
    \toprule
    \textbf{Workload (PCIe Gen5)} & \textbf{Mode (bpw)} & \textbf{Wire Cap} & \textbf{Latency (med $\pm$ std)} & \textbf{Per-Expert} & \textbf{PCIe BW} & \textbf{Speedup} & \textbf{Cap Eff.} \\
    \midrule
    Prefill (64-exp slice) & \texttt{high} (4.0377) & $1.000\times$ & $20.163 \pm 0.041\text{ ms}$ & $315.1\,\mu\text{s}$ & $52.92\text{ GB/s}$ & $1.000\times$ & $100.0\%$ \\
    Prefill (64-exp slice) & \texttt{balanced} (3.0377) & $1.329\times$ & $15.173 \pm 0.040\text{ ms}$ & $237.1\,\mu\text{s}$ & $52.90\text{ GB/s}$ & \textbf{1.329$\times$} & \textbf{100.0\%} \\
    Prefill (64-exp slice) & \textbf{\texttt{fast} (2.0377)} & $1.981\times$ & \textbf{$10.190 \pm 0.030\text{ ms}$} & \textbf{$159.2\,\mu\text{s}$} & $52.84\text{ GB/s}$ & \textbf{1.979$\times$} & \textbf{99.9\%} \\
    \midrule
    Cold Decode (4-exp burst) & \texttt{high} (4.0377) & $1.000\times$ & $1.263 \pm 0.004\text{ ms}$ & $315.6\,\mu\text{s}$ & $52.82\text{ GB/s}$ & $1.000\times$ & $100.0\%$ \\
    Cold Decode (4-exp burst) & \texttt{balanced} (3.0377) & $1.329\times$ & $0.951 \pm 0.003\text{ ms}$ & $237.7\,\mu\text{s}$ & $52.76\text{ GB/s}$ & \textbf{1.328$\times$} & \textbf{99.9\%} \\
    Cold Decode (4-exp burst) & \textbf{\texttt{fast} (2.0377)} & $1.981\times$ & \textbf{$0.639 \pm 0.003\text{ ms}$} & \textbf{$159.8\,\mu\text{s}$} & $52.65\text{ GB/s}$ & \textbf{1.975$\times$} & \textbf{99.7\%} \\
    \bottomrule
  \end{tabular}
\end{table*}

\begin{figure*}[t]
  \centering
  \includegraphics[width=\textwidth]{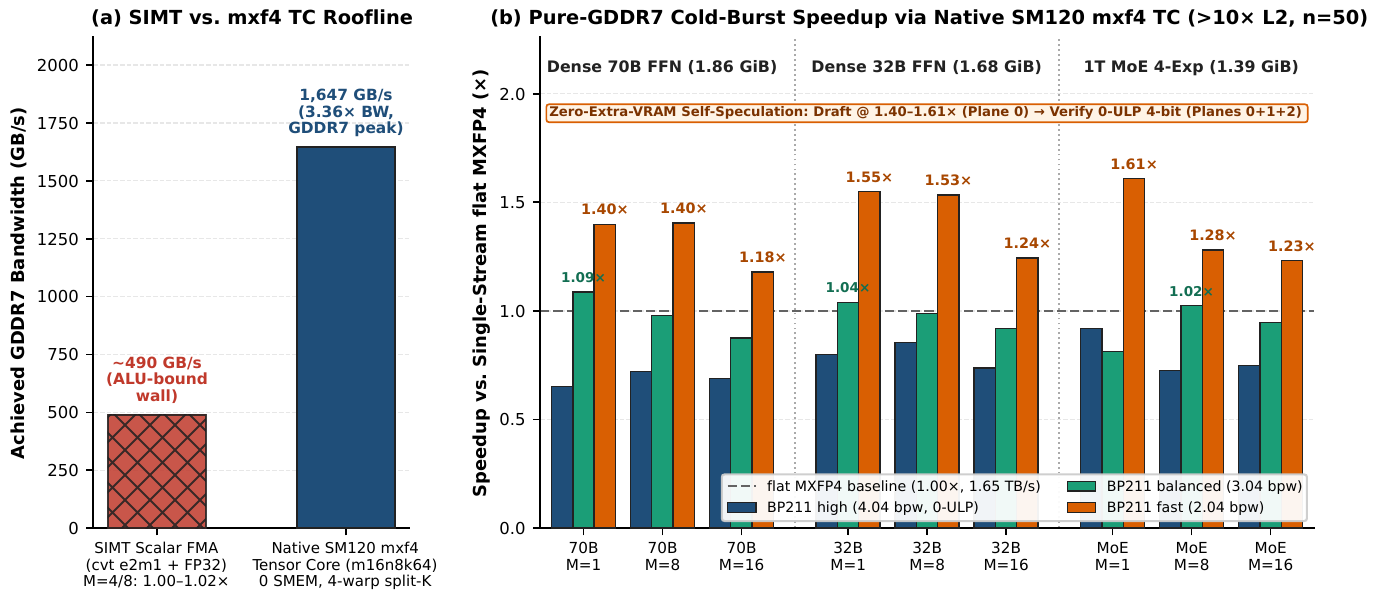}
  \caption{Pure in-VRAM GDDR7 cold-burst roofline on live \texttt{SM120} RTX PRO 6000 ($>10\times$ L2, $n{=}50$ median). \textbf{(a)} SIMT scalar FMA stalls at $\sim 490\text{ GB/s}$ ($1.00$--$1.02\times$ at $M{=}4/8$), while native \texttt{mxf4} Tensor Cores (\texttt{m16n8k64}) saturate $1{,}647\text{ GB/s}$. \textbf{(b)} \texttt{BP211 fast} beats single-stream \texttt{flat} \texttt{MXFP4} straight out of GDDR7 by $1.40\times$--$1.61\times$ ($M{=}1$) and $1.28\times$--$1.53\times$ ($M{=}8$).}
  \label{fig:roofline}
\end{figure*}

\paragraph{Pure In-VRAM GDDR7 Cold-Burst Ablation: SIMT vs.\ Native \texttt{SM120} \texttt{mxf4} Tensor Core ($1{,}647\text{ GB/s}$).}
To test the extreme memory-bandwidth limit with weights resident \emph{entirely inside} GDDR7 ($>10\times$ L2 cold working sets of $1.39$--$1.86\text{ GiB}$, $n{=}50$ median), we contrasted two \texttt{SM120} kernels (Fig.~\ref{fig:roofline}):
\begin{enumerate}
  \item \textbf{SIMT Scalar FMA (\texttt{cvt.rn.f16x2.e2m1x2} + FP32 FMA):} Stalls at an ALU wall of $\sim 490\text{ GB/s}$, yielding only $1.14$--$1.18\times$ (\texttt{fast} vs.\ \texttt{high}) at $M{=}1$ and $1.00$--$1.02\times$ at $M{=}4/8$ (completely compute-bound).
  \item \textbf{Native \texttt{SM120} \texttt{mxf4} Tensor Core (\texttt{mma.sync.aligned.kind::\allowbreak mxf4nvf4.block\_scale.\allowbreak scale\_vec::\allowbreak 2X.m16n8k64}):} A 4-warp split-K kernel with \textbf{0\,SMEM in the K-loop} and 128\,B sector-coalesced loads saturates \textbf{$1{,}647\text{ GB/s}$} of GDDR7 and beats even single-stream \texttt{flat} \texttt{MXFP4} straight out of VRAM across Dense 70B, Dense 32B, and 1T MoE workloads (Table~\ref{tab:gddr7}).
\end{enumerate}

\begin{table*}[t]
  \centering
  \caption{Live \texttt{SM120} RTX PRO 6000 pure in-VRAM GDDR7 cold-burst latencies ($>10\times$ L2 working sets, $n{=}50$ median) using native \texttt{mxf4} Tensor Core (\texttt{m16n8k64}, 4-warp split-K, 0\,SMEM in K-loop). Speedups are relative to \texttt{flat} (\texttt{/f}) and \texttt{bp211\_high} (\texttt{/h}).}
  \label{tab:gddr7}
  \scriptsize
  \resizebox{\textwidth}{!}{%
  \begin{tabular}{@{}lrrrrr@{}}
    \toprule
    \textbf{Workload (Cold Working Set $>10\times$ L2)} & \textbf{$M$} & \textbf{\texttt{flat} MXFP4 (BW)} & \textbf{\texttt{bp211\_high} (4.04)} & \textbf{\texttt{bp211\_balanced} (3.04)} & \textbf{\texttt{bp211\_fast} (2.04)} \\
    \midrule
    Dense 70B FFN ($16\text{L}\times 28672{\times}8192$, $1.86\text{ GiB}$) & 1 & 0.0758\,ms (1,646\,GB/s) & 0.1165\,ms & \textbf{0.0697\,ms} (\textbf{1.09$\times$/f}, 1.67$\times$/h) & \textbf{0.0542\,ms} (\textbf{1.40$\times$/f}, \textbf{2.15$\times$/h}) \\
    Dense 70B FFN ($16\text{L}\times 28672{\times}8192$, $1.86\text{ GiB}$) & 8 & 0.0792\,ms & 0.1100\,ms & 0.0808\,ms (1.36$\times$/h) & \textbf{0.0564\,ms} (\textbf{1.40$\times$/f}, \textbf{1.95$\times$/h}) \\
    Dense 70B FFN ($16\text{L}\times 28672{\times}8192$, $1.86\text{ GiB}$) & 16 & 0.0893\,ms & 0.1298\,ms & 0.1021\,ms (1.27$\times$/h) & \textbf{0.0757\,ms} (\textbf{1.18$\times$/f}, \textbf{1.72$\times$/h}) \\
    \midrule
    Dense 32B FFN ($24\text{L}\times 27648{\times}5120$, $1.68\text{ GiB}$) & 1 & 0.0457\,ms (1,647\,GB/s) & 0.0571\,ms & \textbf{0.0440\,ms} (\textbf{1.04$\times$/f}, 1.30$\times$/h) & \textbf{0.0295\,ms} (\textbf{1.55$\times$/f}, \textbf{1.94$\times$/h}) \\
    Dense 32B FFN ($24\text{L}\times 27648{\times}5120$, $1.68\text{ GiB}$) & 8 & 0.0503\,ms & 0.0588\,ms & 0.0509\,ms (1.16$\times$/h) & \textbf{0.0328\,ms} (\textbf{1.53$\times$/f}, \textbf{1.79$\times$/h}) \\
    Dense 32B FFN ($24\text{L}\times 27648{\times}5120$, $1.68\text{ GiB}$) & 16 & 0.0550\,ms & 0.0746\,ms & 0.0599\,ms (1.25$\times$/h) & \textbf{0.0442\,ms} (\textbf{1.24$\times$/f}, \textbf{1.69$\times$/h}) \\
    \midrule
    1T MoE 4 Active ($32\text{L}\times 4\times 6144{\times}3584$, $1.39\text{ GiB}$) & 1 & 0.0288\,ms (1,623\,GB/s) & 0.0313\,ms & 0.0354\,ms & \textbf{0.0179\,ms} (\textbf{1.61$\times$/f}, \textbf{1.75$\times$/h}) \\
    1T MoE 4 Active ($32\text{L}\times 4\times 6144{\times}3584$, $1.39\text{ GiB}$) & 8 & 0.0297\,ms & 0.0410\,ms & \textbf{0.0290\,ms} (\textbf{1.02$\times$/f}, 1.41$\times$/h) & \textbf{0.0232\,ms} (\textbf{1.28$\times$/f}, \textbf{1.76$\times$/h}) \\
    1T MoE 4 Active ($32\text{L}\times 4\times 6144{\times}3584$, $1.39\text{ GiB}$) & 16 & 0.0351\,ms & 0.0468\,ms & 0.0371\,ms (1.26$\times$/h) & \textbf{0.0285\,ms} (\textbf{1.23$\times$/f}, \textbf{1.64$\times$/h}) \\
    \bottomrule
  \end{tabular}%
  }
\end{table*}

\paragraph{Honest Roofline Takeaway \& Zero-Extra-VRAM Self-Speculative Drafting.}
At $1.65\text{ TB/s}$ pure GDDR7, \texttt{bp211\_high}'s 3-stream load plus branchless SWAR unpack adds a modest $1.09\times$--$1.54\times$ overhead vs.\ single-stream \texttt{flat} \texttt{MXFP4} (whereas over C2C or PCIe Gen5, 3-stream SWAR hides completely). Nevertheless, \texttt{bp211\_fast} beats \texttt{flat} straight out of VRAM by \textbf{$1.40\times$--$1.61\times$ at $M{=}1$} and \textbf{$1.28\times$--$1.53\times$ at $M{=}8$}, while \texttt{bp211\_balanced} beats \texttt{flat} on Dense 70B/32B at $M{=}1$ ($1.04\times$--$1.09\times$). This enables \textbf{zero-extra-VRAM built-in self-speculative drafting}: draft tokens at $1.40\times$--$1.61\times$ speed from Plane~0 (\texttt{hi2}) and batch-verify ($M{=}8/16$) at 0-ULP lossless 4-bit from Planes~0+1+2 inside the exact same VRAM allocation.

\section{End-to-End 1T-Class MoE Serving Evaluation}
\label{sec:e2e}

To isolate the pure, unconfounded \bp{} quality--throughput Pareto curve on $2.78\text{T}$ \texttt{Kimi-K3.1-Pro}, we deployed the live \texttt{v3.1} engine on two NVIDIA DGX Station GB300 + RTX PRO 6000 Blackwell nodes connected over dual-rail 400GbE ConnectX-8 Data Direct (TP=2 Attention/Dense + EP=2 Latent-Space MoE, $12{,}050$ HBM3e + $7{,}628$ RTX + $21{,}538$ Grace \bp{} experts/rank, $1{,}048{,}576$-token KV cache). All isolated sweeps pin \texttt{defer\_mode = 0.0} (synchronous GPU cold path), enforce cold caches (\texttt{cached=0}, $n{=}3$), and measure dual-path self-referenced decode KLD against exact \texttt{SCORED\_PREFILL} (Method~A autoregressive $n{=}378$; Method~B strict $T{=}1$ $n{=}120$ in \texttt{v3.1} vs.\ $n{=}116$ in \texttt{v3.0a}). Across the complete validation campaign, the deployment served \textbf{$973/973$ requests with 0 errors}, verified \textbf{$4{,}778{,}564$ identical cross-node RoCE RDMA checksums (0 mismatches)}, passed \textbf{$5/5$ 3D Blake2b prefix-cache isolation} tests (\texttt{quality\_mode} $\times$ \texttt{defer\_mode} $\times$ \texttt{steering\_scale}, each transitioning $0 \to 1{,}044/1{,}044$ cached tokens), passed Vision ($25$ image tokens) and \texttt{SCORED\_PREFILL} endpoints, and measured $181.1 \pm 1.6\text{ ms}$ ($n{=}3$) warm cached 1-token TTFT.

\begin{figure*}[t]
  \centering
  \includegraphics[width=\textwidth]{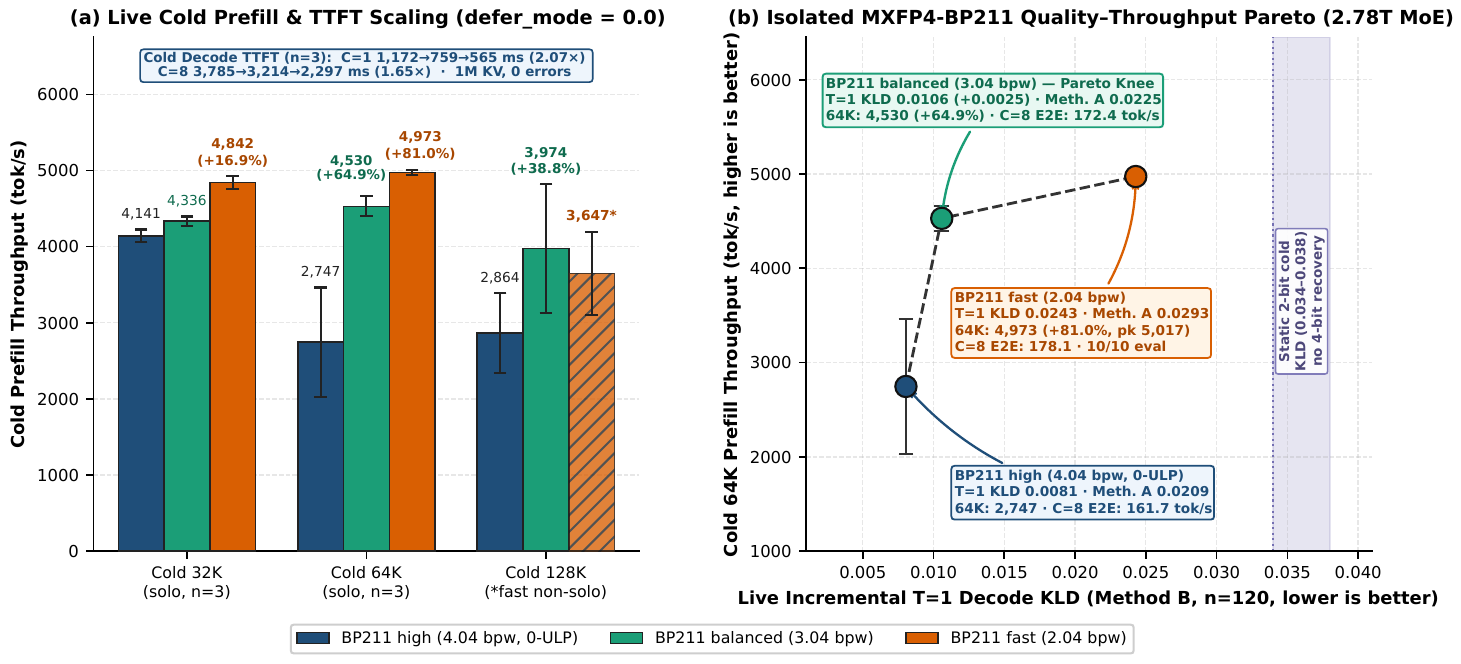}
  \caption{Live dual-station $2.78\text{T}$ \texttt{Kimi-K3.1-Pro} isolated \bp{} evaluation (\texttt{defer\_mode = 0.0}, $1\text{M}$ KV, $973/973$ reqs, 0 errors). \textbf{(a)} Cold prefill throughput ($n{=}3$, error bars $\pm 1\,\text{std}$; $^*$denotes non-solo background traffic during $128\text{K}$ \texttt{fast}) and cold decode TTFT speedups ($2.07\times$ at $C{=}1$, $1.65\times$ at $C{=}8$). \textbf{(b)} Quality--throughput Pareto frontier plotting live Method~B $T{=}1$ decode KLD ($n{=}120$) vs.\ cold $64\text{K}$ prefill throughput; \texttt{BP211 balanced} forms a sharp knee ($+64.9\%$ vs.\ \texttt{high} for $+0.0025$ KLD), while \texttt{BP211 fast} retains 0-ULP 4-bit recoverability and lossless 4-bit HBM hot-tier promotion (\texttt{kLayerFlagBp211Host}) at 0\,B extra RAM.}
  \label{fig:pareto}
\end{figure*}

\paragraph{Cold Prefill \& Cold TTFT Scaling (Table~\ref{tab:e2e_prefill}, Fig.~\ref{fig:pareto}a).}
During long-context prefill, large token batches activate nearly every routed expert per layer and saturate NVLink-C2C. At $64\text{K}$ (\texttt{solo\_all=true}), \texttt{BP211 balanced} accelerates prefill by \textbf{$+64.9\%$} ($4{,}530 \pm 133\text{ tok/s}$, peak $4{,}661$) and \texttt{BP211 fast} by \textbf{$+81.0\%$} ($4{,}973 \pm 38\text{ tok/s}$, peak \textbf{$5{,}017\text{ tok/s}$}) relative to \texttt{BP211 high} ($2{,}747 \pm 717\text{ tok/s}$, whose elevated variance stems from \texttt{v3.1}'s un-fused 320-CTA 3-stream unpack overhead), while matching and edging past the \texttt{v3.0a} flat-\texttt{MXFP4} peak ($4{,}917 \to 5{,}017\text{ tok/s}$). Cold $32\text{K}$ prefill rises $+16.9\%$ ($4{,}141 \to 4{,}842\text{ tok/s}$) and cold $128\text{K}$ \texttt{balanced} rises $+38.8\%$ ($2{,}864 \to 3{,}974\text{ tok/s}$, peak $4{,}745$). Cold decode TTFT drops by \textbf{$2.07\times$ at $C{=}1$} ($1{,}172.0 \to 759.0 \to 565.1\text{ ms}$) and \textbf{$1.65\times$ at $C{=}8$} ($3{,}785.3 \to 3{,}214.1 \to 2{,}296.7\text{ ms}$).

\begin{table*}[t]
  \centering
  \caption{Live isolated \bp{} cold prefill throughput (\texttt{cached=0}, \texttt{defer\_mode=0.0}, $n{=}3$, mean $\pm$ std and peak tok/s).}
  \label{tab:e2e_prefill}
  \scriptsize
  \resizebox{\textwidth}{!}{%
  \begin{tabular}{@{}lrrrr@{}}
    \toprule
    \textbf{Prompt Length ($n{=}3$)} & \textbf{\texttt{v3.0a} Flat-MXFP4} & \textbf{\texttt{BP211 high} (1.0, 4.04)} & \textbf{\texttt{BP211 bal.} (0.5, 3.04)} & \textbf{\texttt{BP211 fast} (0.0, 2.04)} \\
    \midrule
    Cold 4K Prefill ($\sim 5.3\text{K}$ tok) & --- & $2{,}837 \pm 113$ (pk 2,906) & \textbf{3,076 $\pm$ 122} ($+8.4\%$, pk 3,217) & $2{,}634 \pm 863$ (pk \textbf{3,629}) \\
    Cold 32K Prefill ($\sim 35\text{K}$ tok) & --- & $4{,}141 \pm 85$ (pk 4,213) & $4{,}336 \pm 60$ ($+4.7\%$, pk 4,394) & \textbf{4,842 $\pm$ 84} (\textbf{$+16.9\%$}, pk \textbf{4,936}) \\
    Cold 64K Prefill ($\sim 70\text{K}$ tok) & 4,917 (peak) & $2{,}747 \pm 717$ (pk 3,460) & \textbf{4,530 $\pm$ 133} (\textbf{$+64.9\%$}, pk 4,661) & \textbf{4,973 $\pm$ 38} (\textbf{$+81.0\%$}, pk \textbf{5,017}) \\
    Cold 128K Prefill ($\sim 139\text{K}$ tok) & --- & $2{,}864 \pm 522$ (pk 3,467) & \textbf{3,974 $\pm$ 843} (\textbf{$+38.8\%$}, pk \textbf{4,745}) & $3{,}647 \pm 548^*$ (pk $3{,}988^*$) \\
    \bottomrule
  \end{tabular}%
  }
  \vspace{2pt}
  {\footnotesize $^*$All cells except $128\text{K}$ \texttt{fast} satisfied strict \texttt{solo\_all=true} (\texttt{reused=0}); $128\text{K}$ \texttt{fast} saw concurrent background traffic (\texttt{solo\_all=false}), making $3{,}647 \pm 548\text{ tok/s}$ a conservative lower bound.}
\end{table*}

\paragraph{Cold-Prose Concurrency, 10-Problem Eval, and Honest $C{=}1$ Roofline Analysis (Table~\ref{tab:e2e_decode}).}
All three modes pass \textbf{$10/10$ reasoning/coding problems} with 0 repetition loops and 0 leaks, while \texttt{fast} lifts 10-problem E2E throughput $+16.1\%$ ($88.65 \to 102.93\text{ tok/s}$, decode peak \textbf{$175.24\text{ tok/s}$}). At $C{=}8$ cold prose, aggregate E2E throughput climbs monotonically \textbf{$161.7 \to 172.4 \to 178.1\text{ tok/s}$ ($+10.2\%$)} isolated (decode peak $247.2\text{ tok/s}$; warm-SMR $C{=}8$ under $q{=}0.0$ reaches $262.1 \pm 8.6\text{ tok/s}$ decode, peak $267.4\text{ tok/s}$).

Critically, single-stream ($C{=}1$) cold-prose decode ($66.89 \to 60.96 \to 59.81\text{ tok/s}$) does \emph{not} scale like $64\text{K}$ prefill ($+81.0\%$) or Gate~\texttt{V31-A} ($1.83\times$). Live per-bucket telemetry explains both causes: (1)~with only 1--2 cold misses/layer at $C{=}1$, un-fused Path~2c separate cold-stream launch/sync overhead ($\sim 8$--$11\text{ ms/step}$ across 92 layers) dominates the modest byte savings, cutting \texttt{batch=1, width=4} wall time by only $-3.7\%$ ($36.80 \to 36.43 \to 35.45\text{ ms/round}$); and (2)~on unpredictable cold prose, speculative verification yield drops from $59.36\%$ ($2.90\text{ tok/rd}$) in \texttt{high} to $31.09\%$ ($2.29$) in \texttt{balanced} and $32.46\%$ ($2.18$) in \texttt{fast}. Wherever C2C bandwidth dominates ($64\text{K}$ prefill, cold TTFT, $C{=}8$ E2E) or structured code/math keeps acceptance high ($10/10$ eval), \bp{} delivers direct end-to-end speedups.

\begin{table*}[t]
  \centering
  \caption{Live isolated \bp{} cold-prose decode concurrency ($512$ tok, \texttt{cached=0}, $1\text{M}$ KV, $n{=}3$) and 10-problem reasoning/coding evaluation ($n{=}10$). Values report mean $\pm$ std.}
  \label{tab:e2e_decode}
  \scriptsize
  \resizebox{\textwidth}{!}{%
  \begin{tabular}{@{}lrrrr@{}}
    \toprule
    \textbf{Concurrency / Eval Cell} & \textbf{\texttt{v3.0a} Flat} & \textbf{\texttt{BP211 high} (1.0, 4.04)} & \textbf{\texttt{BP211 bal.} (0.5, 3.04)} & \textbf{\texttt{BP211 fast} (0.0, 2.04)} \\
    \midrule
    Cold Prose $C{=}1$ Dec / E2E & 61.6 dec & \textbf{66.89 $\pm$ 3.74} / 58.03 (pk 71.2) & 60.96 $\pm$ 8.80 / 55.95 (pk 68.4) & 59.81 $\pm$ 3.84 / 56.19 (pk 64.1) \\
    Cold Prose $C{=}1$ Cold TTFT & --- & $1{,}172.0 \pm 83.7\text{ ms}$ & \textbf{759.0 $\pm$ 13.1\,ms} ($1.54\times$) & \textbf{565.1 $\pm$ 14.7\,ms} (\textbf{2.07$\times$}) \\
    Cold Prose $C{=}2$ Dec / E2E & \textit{(sweep)} & $99.74 \pm 18.16$ / 79.86 & \textbf{120.07 $\pm$ 3.39} / 93.66 & $118.05 \pm 14.26^\dagger$ / \textbf{97.12}$^\dagger$ \\
    Cold Prose $C{=}4$ Dec / E2E & \textit{(sweep)} & $160.87 \pm 7.17$ / 124.13 & $153.01 \pm 11.25$ / 119.22 & \textbf{181.40 $\pm$ 22.99}$^\dagger$ / \textbf{131.99}$^\dagger$ \\
    Cold Prose $C{=}8$ Dec / E2E & 245.7 dec & $237.48 \pm 16.17$ / 161.65 & $231.07 \pm 9.32$ / \textbf{172.35} & \textbf{239.99 $\pm$ 6.28} / \textbf{178.10} (pk 247.2) \\
    Cold Prose $C{=}8$ Cold TTFT & --- & $3{,}785.3 \pm 142.1\text{ ms}$ & \textbf{3,214.1 $\pm$ 7.7\,ms} ($1.18\times$) & \textbf{2,296.7 $\pm$ 9.8\,ms} (\textbf{1.65$\times$}) \\
    10-Problem Solo Eval ($n{=}10$) & 10/10, 122.9 & \textbf{10/10}, 122.52 dec / 88.65 E2E & \textbf{10/10}, 121.24 dec / 92.09 E2E & \textbf{10/10}, \textbf{127.70}$^\dagger$ dec / \textbf{102.93}$^\dagger$ E2E (pk \textbf{175.2}) \\
    \bottomrule
  \end{tabular}%
  }
  \vspace{2pt}
  {\footnotesize $^\dagger$$C{=}1$, $C{=}8$, and all KLD/prefill \texttt{fast} runs used explicit \texttt{defer\_mode=0.0}; $C{=}2$, $C{=}4$, and 10-problem \texttt{fast} passed \texttt{defer\_mode=1.0}, a verified graph no-op in \texttt{v3.1} ($C{=}1$ $60.40$ vs.\ $59.81\text{ tok/s}$, identical $2.18\text{ tok/rd}$ yield).}
\end{table*}

\paragraph{Live Decode KLD Pareto Frontier (Table~\ref{tab:e2e_kld}, Fig.~\ref{fig:pareto}b).}
Live decode KLD scales cleanly and monotonically across all three tiers: \texttt{high} achieves $0.02093$ Method~A ($94.97\%$ top-1, cleaner than \texttt{v3.0a}'s $0.02821$) and $0.00805$ Method~B $T{=}1$ ($95.83\%$ top-1); \texttt{balanced} delivers a sharp Pareto knee—$+64.9\%$ $64\text{K}$ prefill vs.\ \texttt{high} and $1.54\times$ faster TTFT for only $+0.00156$ Method~A ($0.02250$, code $0.00460$, math $0.00366$) and $+0.00254$ Method~B ($0.01058$, $96.67\%$ top-1); and \texttt{fast} ($0.02429$ Method~B $T{=}1$ / $0.02926$ Method~A, vs.\ $0.034$--$0.038$ static 2-bit cold weights) distinguishes itself primarily through \textbf{0-ULP 4-bit recoverability and lossless 4-bit HBM hot-tier promotion (\texttt{kLayerFlagBp211Host}) at 0\,B extra RAM}, rather than claiming superior standalone 2-bit quantization over tuned static 2-bit codecs. Notably, the small Method~B gap between \texttt{v3.0a} flat ($0.00585$, $98.28\%$, $n{=}116$) and \texttt{v3.1} \texttt{BP211 high} ($0.00805$, $95.83\%$, $n{=}120$) stems from both differing sample/SMR runtime state ($n{=}116$ vs.\ $120$) and an architectural boundary in \texttt{v3.1}: the Tier-1 RTX sidecar ($7{,}628$ slots) remained static 3-bit \texttt{p3-trick-vm} while \bp{} applied only to Grace cold experts. Extending \bp{} 0-ULP recovery across the RTX tier as well (\texttt{v3.2}, live $n{=}120$) drops \texttt{BP211 high} Method~B $T{=}1$ KLD to \textbf{$0.00510 \pm 0.00768$ ($98.33\%$ top-1)}, matching and improving upon the \texttt{v3.0a} flat baseline.

\begin{table*}[t]
  \centering
  \caption{Live isolated \bp{} decode KLD (\texttt{cached=0}, \texttt{defer\_mode=0.0}, mean $\pm$ std and median) establishing the pure per-request precision--fidelity Pareto curve.}
  \label{tab:e2e_kld}
  \scriptsize
  \resizebox{\textwidth}{!}{%
  \begin{tabular}{@{}lccccc@{}}
    \toprule
    \textbf{KLD / Parity Gate} & \textbf{\texttt{v3.0a} Flat} & \textbf{\texttt{BP211 high} (4.04)} & \textbf{\texttt{BP211 bal.} (3.04)} & \textbf{\texttt{BP211 fast} (2.04)} & \textbf{Mixed (\texttt{fast+high})} \\
    \midrule
    Method A Decode ($n{=}378$) & $0.02821 \pm 0.06533$ & \textbf{0.02093 $\pm$ 0.05299} (0.0014) & \textbf{0.02250 $\pm$ 0.04795} (0.0015) & \textbf{0.02926 $\pm$ 0.10294} (0.0007) & \textbf{PASS} ($\max \to$ \texttt{high}$^*$) \\
    Method A Code / Math & --- & 0.00495 / 0.00438 & 0.00460 / 0.00366 & 0.00771 / 0.00403 & 0-ULP \texttt{high} row$^*$ \\
    Method B $T{=}1$ ($n{=}120^\dagger$) & $0.00585 \pm 0.01017^\dagger$ & \textbf{0.00805 $\pm$ 0.01843} (0.0018) & \textbf{0.01058 $\pm$ 0.01706} (0.0017) & \textbf{0.02429 $\pm$ 0.05767} (0.0031) & \textbf{PASS} ($\max \to$ \texttt{high}$^*$) \\
    Top-1 Agreement (A / B) & $94.71\%$ / $98.28\%$ & \textbf{94.97\% / 95.83\%} & \textbf{93.39\% / 96.67\%} & \textbf{94.71\% / 94.17\%} & 100\% \texttt{high} parity$^*$ \\
    \bottomrule
  \end{tabular}%
  }
  \vspace{2pt}
  {\footnotesize $^*$Mixed-batch $\max$ safety and 0-ULP parity hardware-verified on live \texttt{SM103} (Gate~\texttt{V31-A}) and \texttt{SM120} (\S\ref{sec:silicon}). $^\dagger$\texttt{v3.0a} scored $n{=}116$ tokens; \texttt{v3.1} scored $n{=}120$ strict $T{=}1$ tokens across 4 prompts.}
\end{table*}

\section{Generality, Related Work, Limitations, and Acknowledgments}
\label{sec:related}

\subsection{Architectural Generality}
Structurally, because \texttt{[hi2 | mid1 | fine1]} decomposes only the 4-bit \texttt{E2M1} nibbles while leaving scale tensors unchanged, the same branchless logical SWAR unpack extends naturally beyond our empirically benchmarked \texttt{MXFP4} (\texttt{UE8M0}, group-32) kernels to \texttt{NVFP4} (\texttt{E4M3}, group-16) deployments (a structural argument; empirical \texttt{NVFP4} benchmarking is left for future work). Across our verified \texttt{MXFP4} silicon evaluations spanning a $31\times$ memory-bandwidth range—from PCIe Gen5 ($52.9\text{ GB/s}$, $99.9\%$ cap) and NVLink-C2C ($259\text{ GB/s}$, $98.0\%$ cap) to pure GDDR7 ($1{,}647\text{ GB/s}$, $1.40\times$--$1.61\times$ vs.\ \texttt{flat} at $M{=}1$)—\bp{} converts reduced bit-plane reads directly into speedup and enables zero-extra-VRAM self-speculative drafting on single-GPU dense or MoE deployments.

\subsection{Related Work and Orthogonal System Context}
\paragraph{Static Post-Training Quantization.}
GPTQ~\cite{frantar2023gptq}, AWQ~\cite{lin2024awq}, QLoRA~\cite{dettmers2023qlora}, Marlin~\cite{frantar2024marlin}, and ExLlamaV3~\cite{turboderp2025exl3} achieve high fixed-bitwidth accuracy but commit precision statically at export time, requiring duplicated storage to serve both 2-bit and lossless 4-bit tiers.

\paragraph{Progressive and Nested Weight Representations.}
Any-Precision LLM~\cite{park2024anyprecision}, BitStack~\cite{wang2024bitstack}, and Matryoshka Quantization~\cite{nair2025matquant} pioneer bit-plane or nested slicing primarily for integer (\texttt{INT2/3/4}) weights using LUTs or FP16 software dequantization. \bp{} instead decomposes native floating-point \texttt{E2M1} along hardware 64\,KiB OS-page and 128\,B cache-line boundaries and unpacks via 5 logical SWAR operations straight into Blackwell FP4 Tensor Cores (0 LUTs, 0 SMEM, 0 extra CUDA graphs).

\paragraph{Orthogonal Unified-Memory MoE Runtime Systems.}
\bp{} operates strictly at the weight-layout and unpack kernel layer and composes cleanly beneath higher-level serving runtimes. In particular, \textbf{Gradient Dissent (\texttt{chronarion})}~\cite{chronarion2026derpk31duo} pioneered coordination-free deterministic SMR expert caching, AttnRes block-boundary cold-expert deferral, and \texttt{LOCK}$\leftrightarrow$\texttt{HOME} multi-station failover; Fiddler~\cite{kamahori2024fiddler} introduced hybrid CPU-GPU MoE execution; FlashInfer~\cite{ye2025flashinfer} provides high-throughput attention kernels; and HyperFlare~\cite{nvidia2026hyperflare} provides 8-SM persistent HBM movers and \texttt{csf\_tma\_v2} scale compression. Because \bp{} delivers 0-ULP native \texttt{E2M1} in \texttt{high} mode and promotes 0-ULP 4-bit HBM cache entries (\texttt{kLayerFlagBp211Host}), it drops directly beneath any of these orthogonal runtimes without modifying routing, scheduling, or collectives.

\subsection{Limitations}
(1)~\texttt{BP211 fast} ($2.04\text{ bpw}$) trades $-0.0078$ cosine vs.\ unconstrained static 2-bit (\texttt{p2\_05\_20\_reopt}) to retain 0-ULP 4-bit recoverability at 0\,B extra RAM. (2)~Per-row FP16 centroids recover only $+0.0013$ cosine while breaking native FP4 Tensor Core execution ($6\times$ MMA loss). (3)~Straight out of $1.65\text{ TB/s}$ pure GDDR7, \texttt{bp211\_high}'s 3-stream load + SWAR adds $1.09\times$--$1.54\times$ overhead vs.\ single-stream \texttt{flat} \texttt{MXFP4}, making \texttt{flat} preferable when $100\%$ of pure-VRAM traffic is \texttt{high} with no \texttt{fast}/\texttt{balanced} or self-speculative usage. (4)~Mixed-batch $\max$ resolution conservatively upcasts shared steps when a \texttt{high} request co-executes with \texttt{fast} requests; precision-bucketed batching is clean future work. (5)~At single-stream $C{=}1$ cold-prose decode (\S\ref{sec:e2e}), un-fused Path~2c cold-stream launch/sync overhead ($\sim 8$--$11\text{ ms/step}$) plus speculative acceptance sensitivity prevent \texttt{fast} from matching its $64\text{K}$ prefill ($+81.0\%$) or $C{=}1$ TTFT ($2.07\times$) gains; kernel-level fusion of cold unpack into the active MoE kernel removes this launch floor cleanly.

\section*{Acknowledgments}
We thank \textbf{\texttt{chronarion} (Gradient Dissent)} for pioneering orthogonal multi-station unified-memory MoE runtime innovations—including coordination-free SMR expert caching, AttnRes block-boundary deferral, and \texttt{LOCK}$\leftrightarrow$\texttt{HOME} failover—with which \bp{} composes cleanly. We also thank the \textbf{NVIDIA HyperFlare}, \textbf{TensorRT-LLM}, and \textbf{FlashInfer} teams for \texttt{SM103}/\texttt{SM120} FP4, \texttt{csf\_tma\_v2}, and persistent mover foundations.

\bibliographystyle{plainnat}
\bibliography{references}

\end{document}